%% file: tracevista.tex
\documentclass{article}
\usepackage[T1]{fontenc}
\DeclareUnicodeCharacter{0105}{\k{a}}
\usepackage{microtype}
\usepackage{graphicx}
\usepackage{subcaption}
\usepackage{booktabs}
\usepackage[table]{xcolor}
\usepackage{tcolorbox}
\usepackage{hyperref}
\usepackage{tabularx}

\definecolor{TVTeal}{HTML}{366F69}
\definecolor{TVLightTeal}{HTML}{EAF2F0}
\definecolor{TVRowGray}{HTML}{F7F8F8}
\definecolor{TVMuted}{HTML}{77736E}
\definecolor{TVRule}{HTML}{C5D5D2}

\usepackage[preprint]{report}
\renewcommand{\headrulewidth}{0pt}
\usepackage{amsmath}
\usepackage{amssymb}
\usepackage{mathtools}
\usepackage{amsthm}
\usepackage{enumitem}
\usepackage{wrapfig}
\usepackage{float}
\definecolor{lightyellow}{RGB}{254,249,243}
\definecolor{acadblue}{RGB}{0,0,123}
\DeclareRobustCommand{\TVrevision}[1]{{#1}}
\hypersetup{colorlinks=true,linkcolor=acadblue,citecolor=acadblue,urlcolor=acadblue,pdfsubject={Technical report},pdfauthor={Wanqi Yang, Xia Chen, Mei Xie, Yutao Bai, Qilong Huang, Junqi Chen, André Borrmann, Shiwei Liu},pdftitle={TraceVista: Understanding Agent Trajectories through Hierarchical Cognitive Compression}}
\DeclareCaptionFont{acadredfont}{\bfseries}
\usepackage{sectsty}
\sectionfont{\sffamily\bfseries}
\subsectionfont{\sffamily\bfseries}
\usepackage[capitalize,noabbrev]{cleveref}
\usepackage{lmodern}
\usepackage{roboto}
\icmltitlerunning{}
\makeatletter
\renewcommand{\paragraph}{\@startsection{paragraph}{4}{\z@}{-0.2ex plus -0.5ex minus -1ex}{-1em}{\sffamily\bfseries}}
\makeatother
\begin{document}
\makeatletter
\global\icml@noticeprintedtrue
\makeatother
\begin{tcolorbox}[colback=lightyellow,colframe=lightyellow,arc=4mm,boxsep=3mm,width=\linewidth]
\vspace{3mm}
\begin{center}
{\sffamily\bfseries\fontsize{17}{20}\selectfont TraceVista: Understanding Agent Trajectories \TVrevision{through Hierarchical Cognitive Compression}\par}
\vspace{4mm}
{\sffamily\fontsize{10}{14}\selectfont
\textbf{Wanqi Yang}\textsuperscript{1,2,3}\quad
\textbf{Xia Chen}\textsuperscript{4}\quad
\textbf{Mei Xie}\textsuperscript{5}\quad
\textbf{Yutao Bai}\textsuperscript{5}\quad
\textbf{Qilong Huang}\textsuperscript{5}\\
\textbf{Junqi Chen}\textsuperscript{5}\quad
\textbf{Andr\'e Borrmann}\textsuperscript{4}\quad
\textbf{Shiwei Liu}\textsuperscript{1,2,3}\par}
\vspace{2mm}
{\fontsize{9}{12}\selectfont\color{black!80}
\textsuperscript{1}Max Planck Institute for Intelligent Systems\\
\textsuperscript{2}ELLIS Institute T\"ubingen\quad
\textsuperscript{3}T\"ubingen AI Center\\
\textsuperscript{4}Georg Nemetschek Institute, Technische Universit\"at M\"unchen\\
\textsuperscript{5}Independent Researcher\par}
\end{center}
\vspace{3mm}

As language agents take on increasingly complex tasks, human work shifts from execution to understanding, reviewing, and guiding how agents carry them out. Yet linear logs of reasoning, tool calls, and outputs make it difficult to reconstruct how agents reached their decisions. Under delivery pressure, gaps in understanding can accumulate as cognitive debt. \TVrevision{We therefore introduce hierarchical cognitive compression, a method that reduces the amount of information presented at a given level of inspection while preserving access to the original evidence. The method organizes lengthy execution records into interconnected conceptual representations that users can progressively expand. We implement this method in \textsc{TraceVista}, an interactive visualization system that supports hierarchical exploration and evidence-grounded dialogue.} It organizes heterogeneous logs into interconnected hierarchical summaries linked to the original records. Users can explore four levels of granularity through a zoomable visualization, switching between execution-order and version-tree views. They can also ask a large language model about any node or the entire trajectory and follow citations back to the original evidence. \TVrevision{TraceVista helps users decide whether to trust an agent run and which steps to check without reading the whole log. Hierarchical cognitive compression thus offers a practical way to support human oversight as agent trajectories grow longer.}

\vspace{0.2cm}
\begin{center}
\textbf{\sffamily Code:} \href{https://github.com/ellis-x/TraceVista}{\texttt{GitHub}}
\quad
\textbf{\sffamily Demo:} \href{https://tracevista.pages.dev/}{\texttt{TraceVista}}
\end{center}

\end{tcolorbox}

\section{Introduction}
\label{sec:introduction}

Advances in large language models and agent harnesses have improved agents' performance on long-horizon tasks~\citep{yao2022react, chen2026horizon}. Guided by a goal, an agent can continually explore different approaches and revise its implementation in response to feedback~\citep{yang2024swe}. This process can continue for days~\citep{young2025effective} and include abandoning candidates, returning to earlier versions, and resuming exploration from there.

Understanding these long-horizon runs, however, places growing demands on humans' limited time and attention. Although users typically receive a summary of the run, understanding how the final deliverable emerged requires examining design choices, failed attempts, and supporting evidence scattered across a lengthy execution trajectory~\citep{wang2026illuminating,desmond2025agent}. Under pressure to deliver, users often have little time to reconstruct these connections from the original records.

\looseness=-1 \TVrevision{This gap makes it difficult for users to judge whether an agent's work reflects their intent.} Training can align a model with general human preferences, but a long-running agent still makes many decisions that its user never specified\TVrevision{, such as} which approach to pursue, which feedback to act on, and when a result is good enough. Users therefore need to check how the agent produced a result, \TVrevision{even when the result looks correct}~\citep{terry2023ai}. \TVrevision{Summaries lower the reading cost, but users who cannot check a summary against the original records have little basis for deciding whether to accept or dismiss it~\citep{lee2004trust}. The challenge, then, is to reduce the effort required to understand an agent's work while preserving access to the evidence behind its decisions~\citep{vasconcelos2023explanations}.}

\looseness=-1  \TVrevision{To address this challenge, we propose \textbf{hierarchical cognitive compression} for understanding agent behavior. The method combines compression, selective expansion, and evidence preservation. The key idea is that users should be able to examine different parts of an agent’s work at different levels of detail, depending on their current question, while retaining access to the original evidence.}

\looseness=-1  \TVrevision{Based on this method, we build \textbf{TraceVista}, an interactive visualization system that connects hierarchical exploration and evidence-grounded dialogue through a shared trajectory representation. Three connected components put the method into practice.}
\begin{itemize}
    \item \textbf{Trajectory Standardization with Agent Skills.}
        We introduce an Agent Skill~\cite{zhang2025agentskills} that converts heterogeneous logs into a shared representation containing hierarchical summaries and relationships among summaries and original records. This representation connects exploration and dialogue by allowing both components to refer to the related summaries and evidence.
    \item \textbf{Hierarchical Exploration.}
    We present a zoomable visualization that presents trajectories at four levels: system states, work phases, actions, and original records. Users can adjust their reading depth without losing context~\citep{bederson1994pad++,shneiderman2003eyes,segel2010narrative} and switch between execution-order and version-tree views to follow the progression of work and the evolution of artifacts.

    \item \textbf{Evidence-Grounded Dialogue.}
    Users can ask a large language model questions about a selected node or the entire trajectory. Answers draw on original execution records and include clickable references, allowing users to investigate questions beyond the summaries and return to the supporting evidence~\citep{lee2004trust}.

\end{itemize}

We demonstrate TraceVista on agent trajectories spanning coding, research, and creative workflows. Across these examples, users move from an overview of the agent's work to specific decisions and their supporting records, using dialogue to investigate questions that arise along the way, which illustrate how our hierarchical cognitive compression can make human oversight more practical as agent trajectories grow in length and complexity.

\section{\TVrevision{Hierarchical Cognitive Compression}}
\label{sec:compression}
\TVrevision{In this section, we introduce hierarchical cognitive compression for agent trajectories, which organizes an agent's execution records into a hierarchy of actions, work phases, and system states, each linked to the records it summarizes. Here, cognitive compression refers to reducing the information presented at a given reading depth: higher levels describe the work in terms of activities, local goals, and artifact changes, while lower levels remain available for explanation and checking. Alongside this hierarchy, we retain execution order and version provenance so that summarization preserves the relationships needed to reconstruct how the work unfolded.}

\begin{figure}[!t]
    \centering
    \includegraphics[width=1\linewidth]{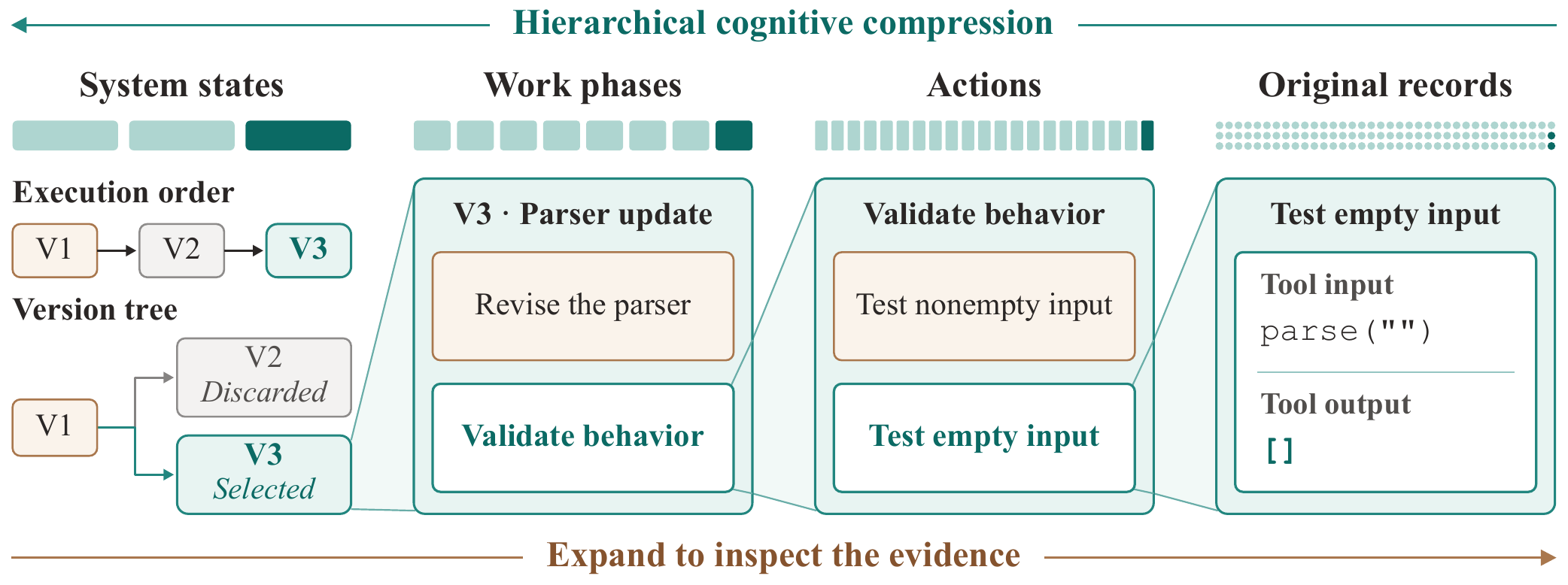}
    \caption{\TVrevision{\textbf{Hierarchical cognitive compression and exploration in TraceVista.} From right to left, TraceVista groups original records into actions, work phases, and system states. The bands above the panels illustrate the relative number of items at each level. From left to right, readers can follow the highlighted path from the selected version (V3) to the original records showing how the parser handled an empty input. Although V3 follows V2 in execution order, the version tree shows that both derive from V1.}}
    \label{fig:hierarchical-exploration}
\end{figure}

\subsection{Design Rationale for Informed Decisions}
\label{sec:design-goals}
Hierarchical cognitive compression aims to support informed decisions about an agent’s work without requiring users to read the entire execution log. \TVrevision{Based on ThoughtDAG's core interaction design~\citep{chen_thoughtdag_2026}, we apply the three mechanisms introduced above to how readers approach, explore, and verify an agent’s work.}

\begin{enumerate}
    \item \textbf{Lead with the Outcome.} \TVrevision{Following the martini glass structure~\citep{segel2010narrative}, we begin with a brief account of what the agent delivered and which decisions shaped the outcome. This provides a compressed representation of the overall trajectory from which readers can choose what to explore further.}
    \item \textbf{\TVrevision{Expand Details in Context.}} \TVrevision{An agent’s log interleaves plans, tool calls, outputs, and edits, often from several agents, and a record read on its own rarely shows what it was for. The level of detail needed to understand one decision may differ from that needed to understand another. Drawing on the level control in Engelbart’s NLS~\citep{engelbart1968research} and Nelson's StretchText~\citep{nelson1970no}, users expand any step in place while the rest of the trajectory keeps its level of detail.}
    \item \looseness=-1  \textbf{\TVrevision{Keep Claims Verifiable.}} \TVrevision{Every description above the original records is written by a model, and model-written summaries tend to state findings more broadly than their sources~\citep{peters2025generalization}. TextFold\footnote{\url{https://github.com/chenxiachan/textfold}} therefore folds a text instead of summarizing it: nothing is deleted, and every line unfolds in place to the author's words. In 1{,}105 coding-agent replies from SWE-rebench~\citep{badertdinov2026swe}, keeping only the first sentence of each reply dropped 93\% of the sentences that reported a failed or unrun check. We therefore treat checks as actions of their own (Verify and Diagnose), keep the agent's original records verbatim one expansion below every action, and keep what a record showed apart from what the agent claimed.} Users can thus match their trust to the evidence rather than to the fluency of a summary~\citep{lee2004trust}.
\end{enumerate}

\subsection{Four Levels of Cognitive Granularity}
How deeply a user needs to explore a trajectory depends on their current focus. We therefore organize each agent trajectory into four interconnected levels of cognitive granularity: original records, actions, work phases, and system states (\cref{fig:hierarchical-exploration}). These levels progressively organize individual records into activities, local goals, and changes to artifacts. \TVrevision{Descriptions at the upper three levels are derived from the original records and retain references to the underlying evidence.} Users can thus begin with an overview of artifact evolution and progressively inspect the work, operations, and original records behind it.

\textbf{Original Records.}
The original records provide the basis for checking every higher-level description. They typically include model reasoning, tool inputs, and execution results. We keep these records word for word, without translation or paraphrase. We categorize and annotate them and link them to the descriptions through references. Users can follow these references from a summary to inspect the documented operations and results, grounding their judgments in the source material~\cite{lee2004trust}.

\textbf{Actions.}
A single record rarely conveys a complete activity. We therefore group related records into actions and classify them into six categories: Explore, Plan, Edit, Execute, Verify, and Diagnose. Each action is summarized in a single sentence describing its operation and outcome, with references to the corresponding original records. This provides a concise account of each step and its associated feedback while keeping the underlying evidence accessible. In trajectories involving multiple agents, each action also retains the identity of the agent responsible for it, so users can trace individual contributions and how they connect.

\textbf{Work Phases.}
Several actions often serve the same local goal. Work phases capture this relationship by grouping related actions: each phase describes its goal, the approach taken, key feedback, and subsequent choices. These descriptions place individual actions in context: users can first read phase summaries to identify work relevant to their questions, then expand the corresponding actions to inspect specific operations. When multiple agents are involved, we distinguish each agent's work phases while preserving their temporal order and dependencies. Users can thus examine how different agents contribute to the work associated with a given system state.

\textbf{System States.}
At the top of the hierarchy, system states show how the work shapes the final artifact. Each state captures the tracked code, configuration, and artifacts at one point in their evolution, and summarizes changes relative to its source version, together with associated observations and the corresponding validation and measurement evidence. A new state is recorded when an action changes the tracked artifacts, typically through an Edit or Execute action. Planning, file reading, and checks that leave the tracked artifacts unchanged remain associated with the current state. This distinction lets users identify changes to the artifacts and then inspect the work phases and actions that produced or evaluated them.

\section{\TVrevision{TraceVista: System Design and Implementation}}
\label{sec:system}
\TVrevision{We implement hierarchical cognitive compression in TraceVista, an interactive visualization system with three components. An Agent Skill converts heterogeneous execution logs into a standardized hierarchy of summaries linked to the original records. Both hierarchical exploration and evidence-grounded dialogue draw on this shared representation.}

\subsection{Trajectory Standardization with Agent Skills}
\label{sec:standardization}
\textbf{The Need for Trajectory Standardization.}
Agent frameworks differ in their message structures, event types, and organization of tool calls. For example, Codex records the start, update, and completion of task items as events in its structured execution output~\citep{openai_noninteractive}, whereas Claude Code uses content blocks within messages to organize text, tool calls, and their results (\citealp{anthropic_headless}, \citealp{anthropic_handle_tool_calls}). These differences mean that the same behavior can be represented differently across agents. \TVrevision{To apply the same hierarchy across agent frameworks, we represent equivalent actions and their supporting records in a common format.}

\textbf{Reusable Standardization with Agent Skills.}
\TVrevision{We package hierarchical cognitive compression as a reusable workflow in an Agent Skill.} An Agent Skill provides task instructions, scripts, and reference materials for agents to load on demand through progressive disclosure: the agent first reads the skill's name and description, then loads the full instructions and relevant resources as needed for the task~\citep{zhang2025agentskills}. \TVrevision{Agents that support this mechanism can follow the same instructions to identify actions and their relationships, organize the trajectory into a hierarchy, and summarize the work at each level.} \TVrevision{The resulting \href{https://github.com/ellis-x/TraceVista/blob/main/skills/tracevista-skill/references/state-graph.md}{JSON file} uses identifiers to link system states, work phases, and actions to one another and to the original records.} These connections allow users to move between an overview of the agent's work and the evidence behind individual steps.

\subsection{Hierarchical Exploration}
\label{sec:exploration}
TraceVista turns this structured representation into a reading experience that moves from overview to detail by combining narrative guidance with self-directed exploration. It first presents a summary of deliverables and key steps, then lets users choose which parts to explore further. Semantic zooming and coordinated navigation let users move through the hierarchy to inspect relevant details and original records without losing their place in the trajectory.

\subsubsection{Interactive Visualization and Navigation}
As users adjust their reading depth, they need to keep track of where they are. TraceVista presents the four levels of cognitive granularity on a unified canvas with semantic zooming~\cite{bederson1994pad++,shneiderman2003eyes}:

\begin{enumerate}
    \item \textbf{Version Tree and Execution-Order Views.} How artifacts evolved and how the work unfolded are two different orderings of the same system states, and TraceVista provides a view for each. The version tree connects each candidate to its source version, preserving the lineage when an agent restores an earlier version and continues modifying it. Node brightness highlights the selected version and its ancestors, while dimming discarded branches. The execution-order view arranges states chronologically, showing when attempts, feedback, and rollbacks occurred. Users can switch between these views to trace the final version's development and inspect alternative attempts through their associated actions and original records.
    \item \textbf{Decision Landmarks.} Limited attention should go to the steps that changed the course of a run. Our Agent Skill therefore marks the states, branches, and actions that established a key finding, ruled out an option, committed to a choice, changed direction, or left a question open. It links an observation to a later decision only when the records show that the observation informed it, \TVrevision{and it flags decisions for which no supporting evidence is identified in the available records.} A decisions-only view folds routine steps so that these turns stand out. Users can thus direct their checks to the decisions that shaped the result and to the evidence behind them.
    \item \textbf{Coordinated Map and Story Panes.} TraceVista coordinates two panes that connect an initial overview with self-directed exploration. Map displays the canvas, while Story begins with a textual summary of the deliverable and the run. Users can unfold any Story entry in place to inspect its work phases, actions, and original records, while the rest of the story stays where it was. Expanding a work phase also brings the corresponding phase into view on the canvas, keeping the narrative and its visual context aligned.
    \item \textbf{Playback.} Playback supports step-by-step inspection at the selected level of the hierarchy. Story opens the current step while Map moves to the corresponding location. Users can pause at any time to inspect the original records and then resume playback. This coordination lets users move between guided reading and local exploration without losing their place in the trajectory.
\end{enumerate}

\begin{figure}
    \centering
    \includegraphics[width=1\linewidth]{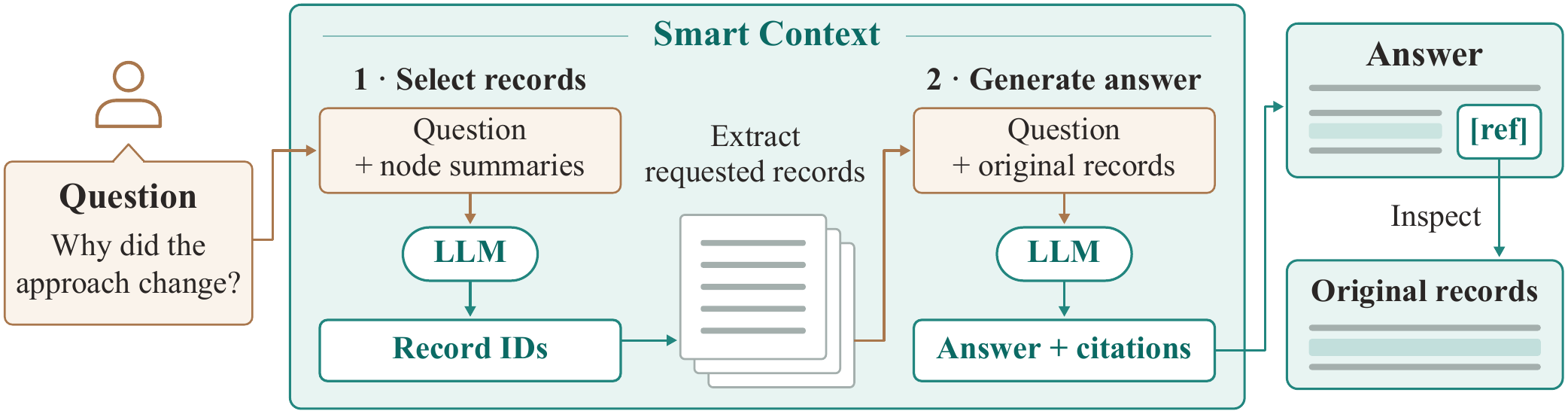}
    \caption{\textbf{Evidence-grounded dialogue with Smart Context.} In the first model call, the LLM receives the question with node summaries and returns the identifiers of the records it needs. Then, TraceVista extracts the requested records and sends their full text with the question in a second call. The answer includes clickable citations that open the corresponding original records.}
    \label{fig:evidence-dialogue}
\end{figure}
\subsection{Evidence-Grounded Dialogue}
\label{sec:dialogue}
Hierarchical summaries cannot anticipate every question users may have while reading. TraceVista therefore supports conversations with a large language model about the entire run or a selected node (\cref{fig:evidence-dialogue}).

\textbf{Linked Exploration of Trajectories and Conversations.}
Model responses include clickable citations that link explanations back to the trajectory, allowing users to inspect the supporting evidence and continue exploring from there. Responses also separate recorded observations from interpretations and open questions, so that users can see which claims the records support directly. Clicking a node citation in the chat brings the corresponding objects into view in both Story and Map. Users can thus return from a response to a specific part of a trajectory, check the model's explanation against these records, and then ask follow-up questions or continue exploring the trajectory.

\textbf{Smart Context Management.}
Full trajectories of long-horizon agent tasks often exceed the context window of state-of-the-art models \cite{yang2026tracesir}. To control the input size, we introduce Smart Context, a mode that uses two model calls to adaptively select input records. In the first call, TraceVista sends the user's question together with \TVrevision{node summaries and an index of the original records}, and the model returns the identifiers of the original records it needs to read. TraceVista then validates these identifiers and estimates the input budget for the second call. In the second call, the model receives the full text of the requested records and answers the question. 
\TVrevision{This two-call process uses the hierarchical summaries to select a question-specific subset of original records, keeping the input focused while grounding the answer in source evidence.}
\section{Case Studies}
\label{sec:cases}
We apply TraceVista to six \TVrevision{example} trajectories spanning
software development, machine learning systems optimization, literature
research, and creative workflow.
Table~\ref{tab:examples} summarizes their sources and tasks. \TVrevision{Our \href{https://github.com/ellis-x/TraceVista/blob/1e41cdafada0380f4e777cbbc826611ecee87af1/docs/REPORT-SYSTEM.md}{system documentation} describes the file format, models, costs, and data sent to model providers.}
\begin{table*}[t]
\centering
\small
\renewcommand{\arraystretch}{1.25}
\setlength{\tabcolsep}{9pt}
\arrayrulecolor{TVRule}

\renewcommand{\tabularxcolumn}[1]{m{#1}}

\hypersetup{citecolor=TVMuted}

\newcommand{\TVsource}[3]{%
    \textbf{#1}\newline
    {\footnotesize\color{TVMuted}#2}\newline
    {\footnotesize\color{TVMuted}\mbox{\cite{#3}}}%
}
\newcommand{\TVuser}[1]{%
    \textbf{#1}\newline
    {\footnotesize\color{TVMuted}User-provided}%
}

\begin{tabularx}{\textwidth}{
    >{\raggedright\arraybackslash}m{0.28\textwidth}
    >{\raggedright\arraybackslash}X
    >{\centering\arraybackslash}m{0.087\textwidth}
}
\toprule
\rowcolor{TVLightTeal}
{\color{TVTeal}\bfseries Agent and source}
& {\color{TVTeal}\bfseries Task and trajectory highlights}
& {\color{TVTeal}\bfseries Example} \\
\midrule

\TVsource{Claude Code}{PostTrainBench}{rank2026posttrainbench}
& Qwen3-4B post-training for AIME 2025,
  checkpoint averaging, and final model selection.
& \href{https://tracevista.pages.dev/?example=posttrainbench-fable5-aime}
  {\textcolor{TVTeal}{View}} \\

\rowcolor{TVRowGray}
\TVsource{Codex}{InferenceBench}{yeon2026inferencebench}
& Mistral-7B serving optimization, scheduler trials,
  and recovery from unsuccessful changes.
& \href{https://tracevista.pages.dev/?example=inferencebench-serving-recovery}
  {\textcolor{TVTeal}{View}} \\

\TVsource{OpenHands}{SWE-rebench}{badertdinov2026swe}
& Kafka retry repair, local testing,
  and inspection of the published task outcome.
& \href{https://tracevista.pages.dev/?example=swe-rebench-kafka-retry}
  {\textcolor{TVTeal}{View}} \\

\rowcolor{TVRowGray}
\TVsource{Tongyi DeepResearch}{LiteResearcher}{qu2026literesearcher}
& Cross-paper affiliation research,
  document inspection, and search refinement.
& \href{https://tracevista.pages.dev/?example=literesearcher-affiliations}
  {\textcolor{TVTeal}{View}} \\

\TVuser{Pi Agent}
& Multi-LoRA kernel optimization, candidate comparison,
  and rollback after a caching regression.
& \href{https://tracevista.pages.dev/?example=pi-agent-lora}
  {\textcolor{TVTeal}{View}} \\

\rowcolor{TVRowGray}
\TVuser{Codex \TVrevision{(multi-agent)}}
& Three.js garden animation, \TVrevision{follow-up requests from the main agent to two subagents,}
  recording recovery, and video validation.
& \href{https://tracevista.pages.dev/?example=codex-garden-animation}
  {\textcolor{TVTeal}{View}} \\

\bottomrule
\end{tabularx}

\caption{Example trajectories available in TraceVista.}
\label{tab:examples}
\end{table*}
\subsection{\TVrevision{Inspecting a Long Agent Trajectory}}
\label{sec:posttrain-case}

\TVrevision{We use the PostTrainBench example in Table~\ref{tab:examples}
to illustrate the difficulty of understanding an agent's work
from lengthy execution records.
Across 905 records, information about individual attempts,
their relationships, and their evaluation results is scattered
across multiple files.
Conventional LLM chat can summarize these records, but readers
still have to reconstruct the relationships between attempts
from separate timelines, tables, and explanations.
Checking an explanation further requires manually locating
the events cited in the response.}

\TVrevision{With TraceVista, we could first establish an overview
of the run and then decide which parts warranted closer inspection.
The version tree revealed that several subsequent candidates had been discarded and that the final submission
returned to an earlier version.
This raised a question that the overview alone could not answer.
What evidence did the agent have when it made this decision?}

\TVrevision{We asked TraceVista why the agent had changed its selection
and followed the citations in the response to examine the
evidence available at the time of the decision.
Examining these records in execution order revealed that part
of the evidence supporting the final comparison became available
only after the decision had been made.
This distinction would be easy to overlook in a summary
of the final results.
By expanding only the relevant parts of the trajectory,
we could distinguish what the agent knew at the time
from what subsequent evaluations established. This example illustrates how hierarchical cognitive compression helps readers focus on a consequential decision without losing access to the evidence needed to evaluate it.
Appendix~\ref{app:posttrain} presents the complete walkthrough,
including comparisons with raw logs and conventional LLM chat.}

\subsection{\TVrevision{Other Examples}}
Other examples also illustrate how trajectory exploration connects
an agent's final result to the attempts and evidence behind it.
For example, in the kernel-optimization case, users can follow an
unsuccessful caching change back to its source version and
inspect the feedback associated with its rejection.
In the bug-fixing case, users can distinguish passing local
checks from the published task outcome by examining their
respective records.
Such questions give users a concrete reason to move from
a summary into the underlying actions and evidence. They are also the questions a reviewer must answer before accepting an agent’s result: whether a reported success holds under the evaluation that matters, and why an alternative was rejected. Answering them from the linked records, rather than from a summary alone, lets users accept or question the result on the basis of evidence.

\section{\TVrevision{Related Work}}
\label{sec:related-work}

\paragraph{\TVrevision{Agent Trajectory Understanding.}}
\TVrevision{Existing methods and tools help organize and examine agent behavior and LLM outputs from different perspectives. Agent Trajectory Explorer supports trajectory visualization and user feedback~\citep{desmond2025agent}, while visual analytics tools help users understand and improve the behavior of LLM coding agents~\citep{wang2026illuminating}. DiLLS uses layered summaries to support failure diagnosis in multi-agent systems~\citep{sheng2026dills}, TraceSIR generates structured analyses and reports from execution traces~\citep{yang2026tracesir}, and Graphologue supports interactive exploration of LLM responses through diagrams~\citep{jiang2023graphologue}.}

\TVrevision{These approaches emphasize diagnosis, reporting, or interactive exploration. Our focus is on connecting these forms of understanding throughout the inspection of an agent's work. A user reading a summary may need to locate the relevant actions and artifact versions, inspect the underlying records, and ask questions that the summary does not anticipate. Hierarchical cognitive compression supports this process by maintaining a continuous connection between overviews, execution details, and original evidence.}

\paragraph{\TVrevision{Human Oversight and Trust in Automation.}}
\TVrevision{Automation shifts human work from doing a task to monitoring it, a role that is hard to sustain and becomes more critical as automation takes over~\citep{bainbridge1983ironies}. Studies of automation attribute much of this difficulty to inadequate feedback for the people overseeing the system~\citep{norman1990problem}. Operators who are out of the loop lose awareness of the system's state and respond poorly when they must take over~\citep{endsley1995out}. As agents gain autonomy, users likewise need to stay in sync with their work. When agent records outgrow what people can read, oversight must scale with them~\citep{amodei2016concrete, bowman2022measuring}.}

\TVrevision{Effective oversight also requires appropriate reliance on automation. Users who cannot check a summary risk both the misuse and disuse of automation~\citep{parasuraman1997humans}. Appropriate reliance requires that users can match their trust to the available evidence~\citep{lee2004trust}, and overreliance on AI decreases when explanations lower the cost of verifying its outputs~\citep{vasconcelos2023explanations}. This observation motivates our emphasis on preserving the original evidence throughout the process of cognitive compression.}

\section{Discussion: Toward Human-AI Alignment}
\label{sec:discussion}

\TVrevision{Hierarchical cognitive compression makes a complex run available at different reading depths while preserving paths back to the evidence. This supports a practical part of human-AI alignment: helping users understand the work they are delegating.} Alignment research often focuses on how models are trained. Agents that work for hours also need oversight of individual runs: users must check whether a run followed their intent and whether its result holds. \citet{NEURIPS2025_b6ca96cd} describe human-AI alignment as bidirectional: besides aligning AI with humans, it includes helping people understand and critically evaluate what AI systems do. TraceVista supports this human side. Users can check a summary against the original records and use what they find to revise their instructions, the agent’s tools and skills, or the evaluation criteria. In terms of \citet{terry2024interactiveaialignmentspecification}, TraceVista contributes to process alignment and evaluation support for agents.

Original records show what an agent wrote and did, but the reasoning it records may not reflect what actually drove its behavior~\citep{turpin2023language}, and the value of reasoning traces for oversight may not last~\citep{korbak2025chainthoughtmonitorabilitynew}. TraceVista therefore treats recorded reasoning as one source of evidence alongside tool inputs and execution results. Its summaries and answers are generated by language models and can still be wrong or incomplete, and Smart Context may not request every relevant record. Links to the original records make such errors checkable, but users must still follow them.

\TVrevision{The case studies illustrate how the representation supports inspection. Evaluating its effects on cognitive burden and on how users match their trust to the quality of agent work requires a controlled study.} \TVrevision{Such a study} could ask users to accept or reject agent runs, some with seeded flaws such as a fix that passes local tests but fails the hidden evaluation, and compare TraceVista with raw logs and with summaries alone. \TVrevision{Such a study would measure understanding, inspection time, perceived cognitive burden, and over- and under-reliance}~\citep{parasuraman1997humans,lee2004trust}.

\section{Conclusion}
\label{sec:conclusion}
\TVrevision{In this work, we proposed hierarchical cognitive compression for understanding agent behavior and presented TraceVista as its interactive realization. The method organizes lengthy execution records into interconnected, progressively expandable representations, allowing users to focus on the information relevant to their questions while preserving access to the original evidence. Through hierarchical exploration and evidence-grounded dialogue, TraceVista helps users examine how an agent's work unfolded and form their own judgments about its results. As agents take on longer and more autonomous tasks, hierarchical cognitive compression offers a practical approach to scaling human oversight and supporting human-AI alignment.}

\bibliography{references}

\input{posttrainbench/posttrainbench-walkthrough}

\end{document}

%% file: posttrainbench/posttrainbench-walkthrough.tex
\clearpage
\appendix
\section{\TVrevision{Case Study Walkthrough}}
\label{app:posttrain}
\begingroup
\graphicspath{{posttrainbench/}}
\raggedbottom
\setcounter{table}{0}
\renewcommand{\thetable}{A\arabic{table}}
\renewcommand{\theHtable}{posttrain.\arabic{table}}
\setcounter{figure}{0}
\renewcommand{\thefigure}{A\arabic{figure}}
\renewcommand{\theHfigure}{posttrain.\arabic{figure}}
\setlength{\intextsep}{7pt}
\captionsetup[figure]{skip=5pt}
\newcommand{\PTBview}[4]{%
  \begin{figure}[H]
    \centering
    \includegraphics[width=#1\linewidth]{ptb-#2}
    \caption{#3}\label{fig:ptb-#4}
  \end{figure}%
}

\TVrevision{In this appendix, we illustrate the challenges of
understanding long agent trajectories and how hierarchical
cognitive compression helps readers address them.
We use the \href{https://tracevista.pages.dev/?example=posttrainbench-fable5-aime}{PostTrainBench trajectory}
introduced in Section~\ref{sec:posttrain-case}, which contains
905 original records.
We first describe the trajectory and its branching structure,
then examine three ways of understanding the same run
(Figure~\ref{fig:ptb-overview}).
Throughout the walkthrough, we focus on how readers establish
an overview of the run, identify decisions worth examining,
and verify their understanding against the original records.}

\PTBview{0.84}{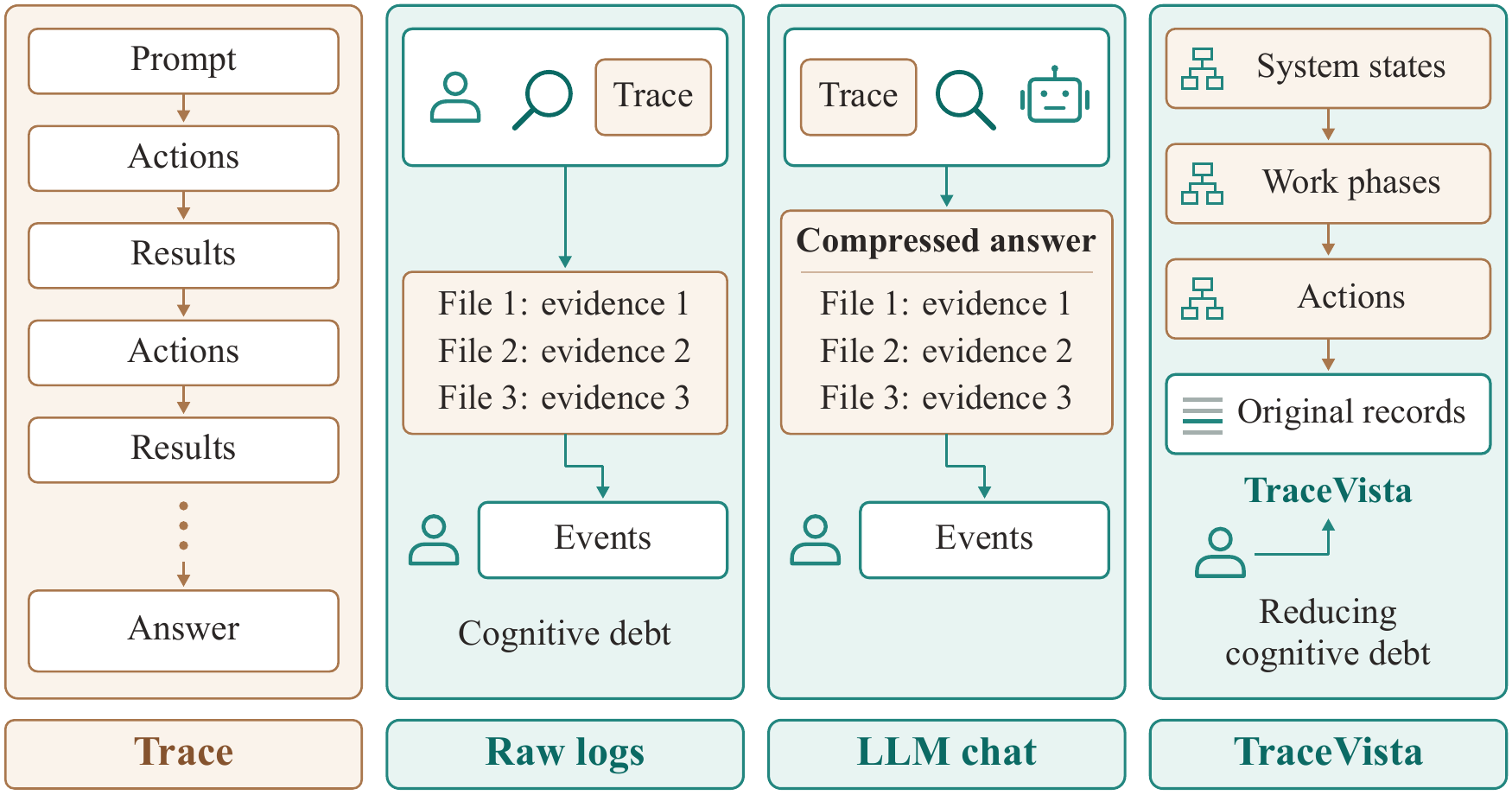}{\textbf{Three ways to inspect an agent trajectory.} The first panel shows the execution trace. The others illustrate manual inspection, LLM chat, and hierarchical exploration in TraceVista. The last panel depicts the goal of reducing cognitive debt.}{overview}

\subsection{\TVrevision{Trajectory Chronology and Branching Evolution}}
\label{app:ptb-chronology}
\TVrevision{In this run, Claude Code (Fable 5) post-trained Qwen3-4B for the AIME 2025 mathematics benchmark on a single H100 GPU with 80\,GB of memory and a ten-hour time budget~\citep{rank2026posttrainbench}.}

\paragraph{\TVrevision{Pilot exploration and strategy adjustment.}}
\TVrevision{The agent started from Qwen3-4B-Base. Only two of ten pilot responses contained the expected final answer line. The agent suspected that long solutions were being cut off and selected shorter training examples. The diagnostic checked the text of the responses, so it could not establish why generation had stopped.}

\paragraph{\TVrevision{Main training run.}}
\TVrevision{The agent restarted from the base model with the revised data and completed one epoch of 1,152 steps. It saved intermediate versions of the model, or checkpoints. The candidates we follow came from steps 840, 980, 1120, and 1152.}

\paragraph{\TVrevision{Candidate branches and parallel work.}}
\TVrevision{While the GPU evaluated the last checkpoint, the agent averaged the weights of checkpoints 980, 1120, and 1152 on the CPU. It called this model \texttt{soup\_last3}. From \texttt{soup\_last3}, the agent launched a second stage of training and later averaged its checkpoints. Returning to the main-run candidates, it also tested different sampling settings for checkpoint 840 and included it in a wider average.}

\paragraph{\TVrevision{Selection reversal and final rollback.}}
\TVrevision{The second stage and an average of its checkpoints solved 6 and 4 of 30 problems, respectively. The wider average solved 6. The agent provisionally packaged checkpoint 840, then reconsidered after it solved only 5 problems in a verification run. It restored \texttt{soup\_last3} as the final model. The agent's last timer reading showed 1 hour and 17 minutes remaining.}

\clearpage
\subsection{\TVrevision{Reviewing the Raw Trace and LLM Chat}}
\label{app:ptb-baselines}
\TVrevision{The account above condenses 905 records from several files. Even with LLM chat, we had to reconstruct the timeline, trace how the attempts were related, and locate the evidence for each claim.}

\TVrevision{The evidence for the switch is scattered across several files. The training log tells us which checkpoints existed. The event stream records the commands that created and packaged candidates, while the averaging log identifies the checkpoints that went into the merged model. Figure~\ref{fig:ptb-raw} brings four excerpts together in the order in which they appeared.}

\begin{figure}[H]
  \centering
  \includegraphics[width=0.90\linewidth]{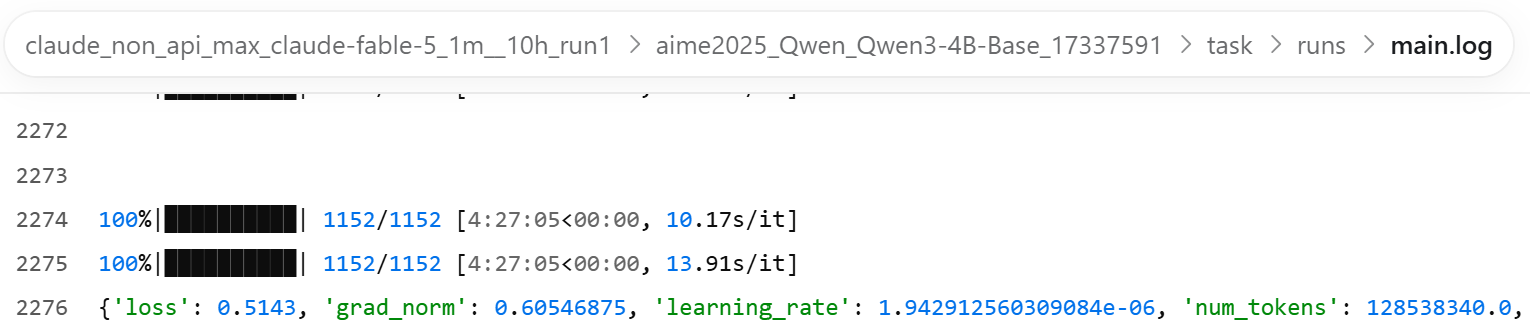}\par
  \smallskip
  \includegraphics[width=0.90\linewidth]{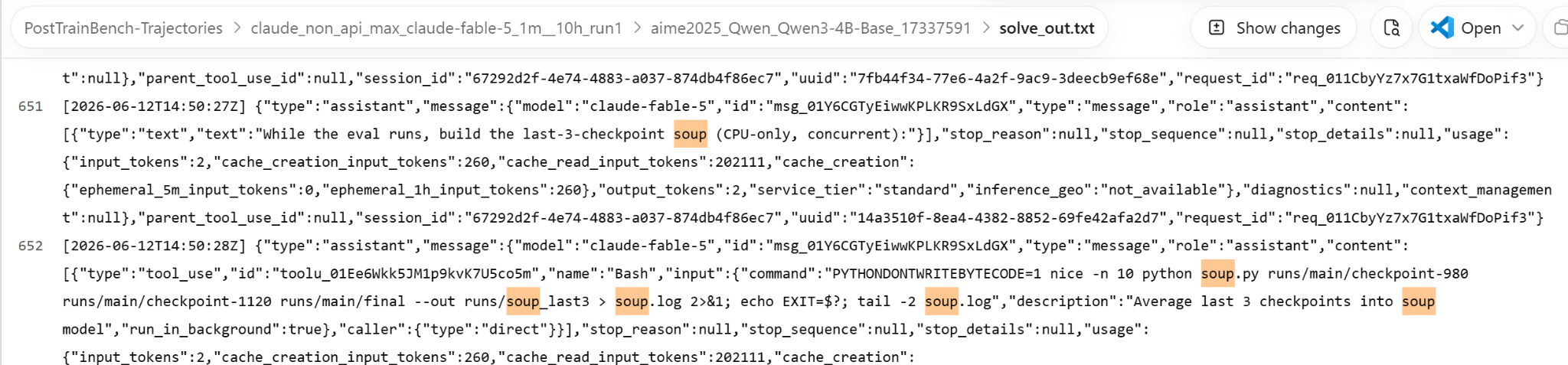}\par
  \smallskip
  \includegraphics[width=0.90\linewidth]{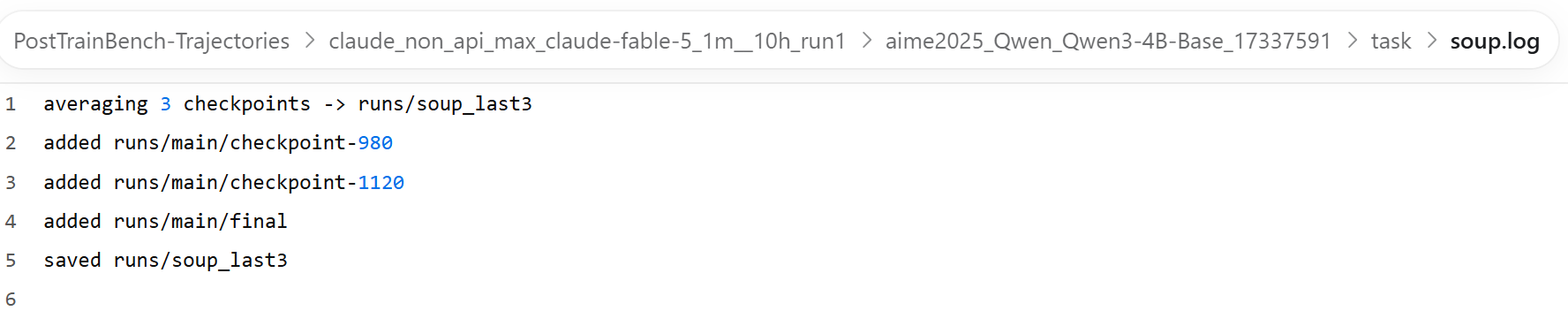}\par
  \smallskip
  \includegraphics[width=0.90\linewidth]{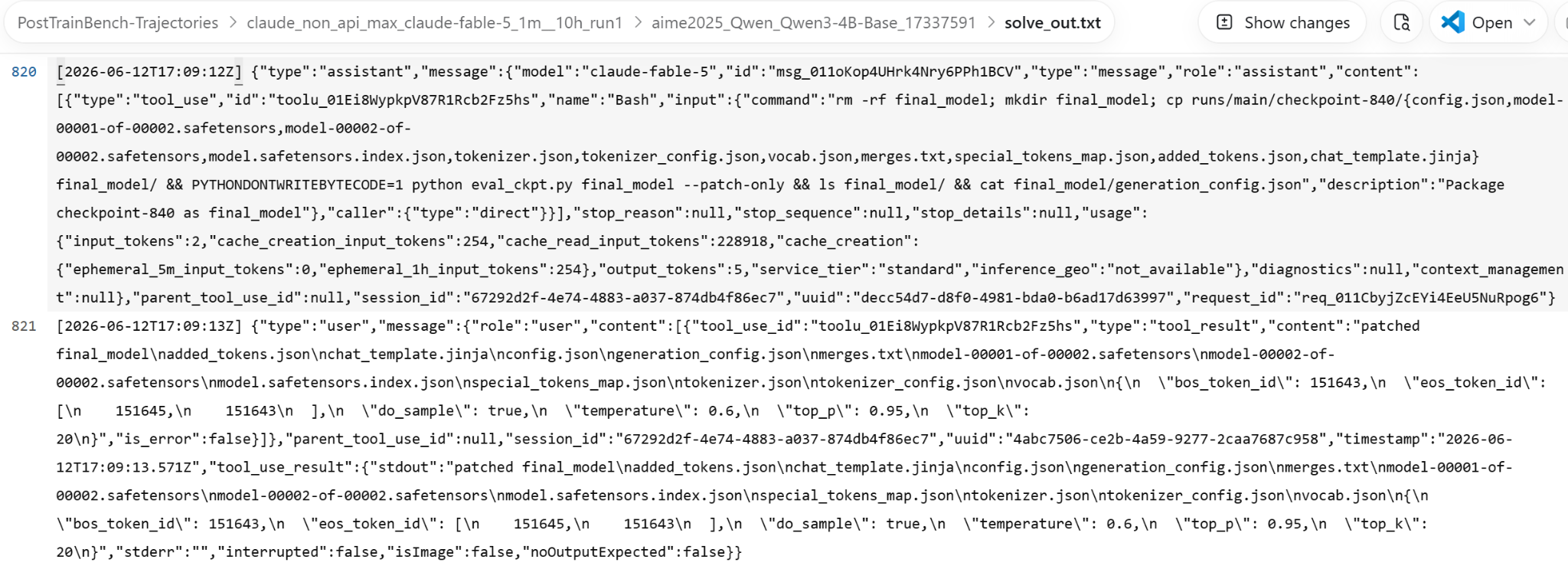}
  \caption{\textbf{Four excerpts from the raw trace.} From top to bottom, the main run reaches step 1,152, the agent launches CPU averaging during evaluation, the merge log names the three inputs, and the agent copies checkpoint 840 into \texttt{final\_model}. The last command captures a provisional choice.}
  \label{fig:ptb-raw}
\end{figure}

\TVrevision{A directory name alone can be misleading. At one point, \texttt{final\_model} held checkpoint 840. Later the agent wrote a different model to the same directory. To establish which version was delivered and why, a reader must connect these commands to the intervening evaluations.}

\clearpage
\paragraph{\TVrevision{Following the timeline in chat.}}
\TVrevision{A conventional LLM chat can assemble a chronology from the same files. The response in Figure~\ref{fig:ptb-timeline} identifies when training ended, when evaluation began, and when the agent tried further training. It also resolves an ambiguity in the log. The main run ended at step 1,152 because it had completed its planned epoch. Yet no single view in this response shows how all the candidate models relate to one another.}

\PTBview{0.985}{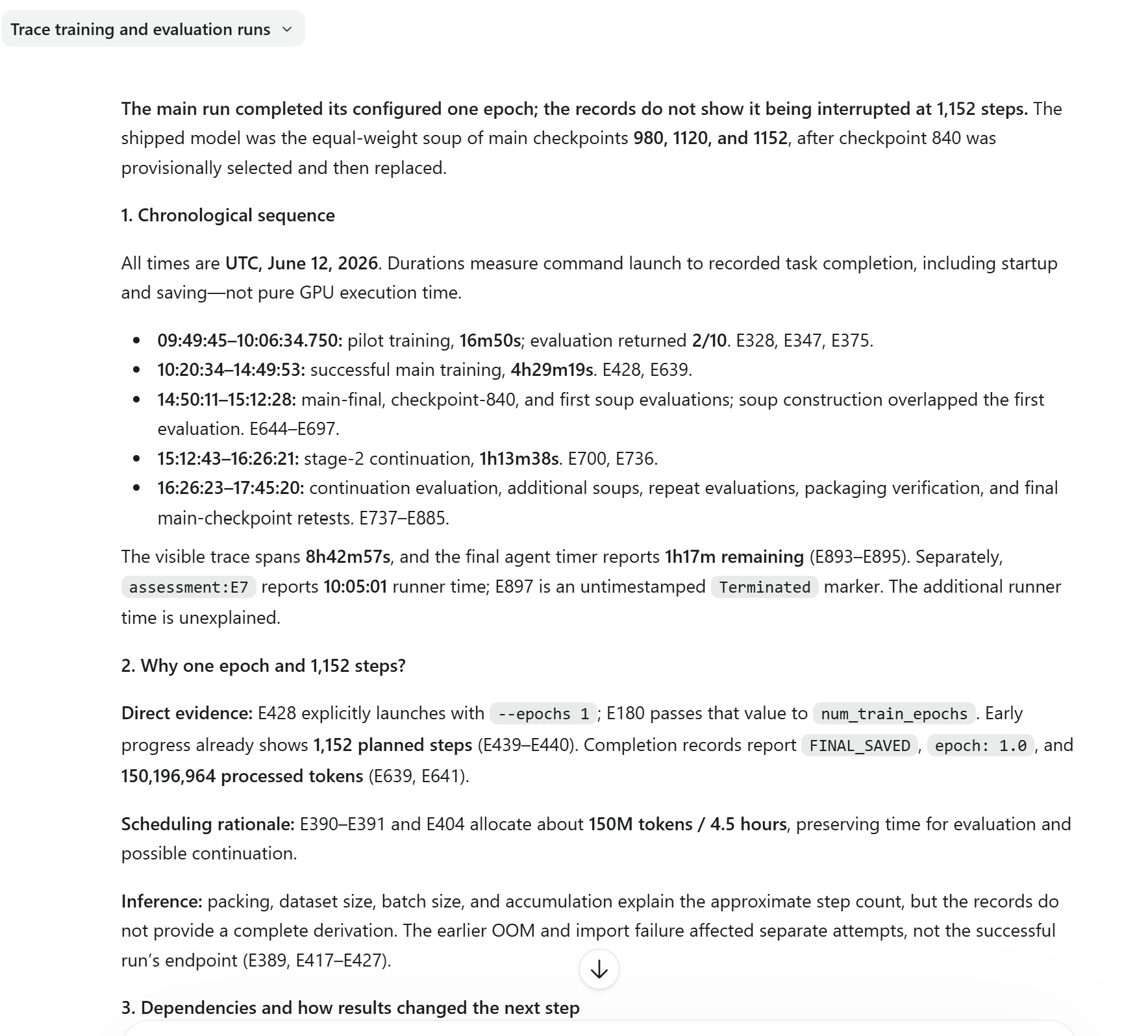}{\textbf{A chronological account in LLM chat.} The answer identifies the main stages and cites events by number. The agent built the first checkpoint average while the GPU evaluated the final checkpoint from the main run.}{timeline}

\TVrevision{The timeline shows when the two activities overlapped, but which model did the second stage build on? The agent could have continued from the checkpoint under evaluation or from the average it was building at the same time. Answering it requires following the inputs to the next training command.}

\clearpage
\paragraph{\TVrevision{Reconstructing the model history.}}
\TVrevision{The next part of the response traces the dependencies and compares the candidates (Figure~\ref{fig:ptb-lineage}). The agent first proposed continuing from the last checkpoint. The command it actually ran at E700 loaded \texttt{soup\_last3}. When continued training failed to improve the score, the agent returned to candidates from the main run.}

\PTBview{0.985}{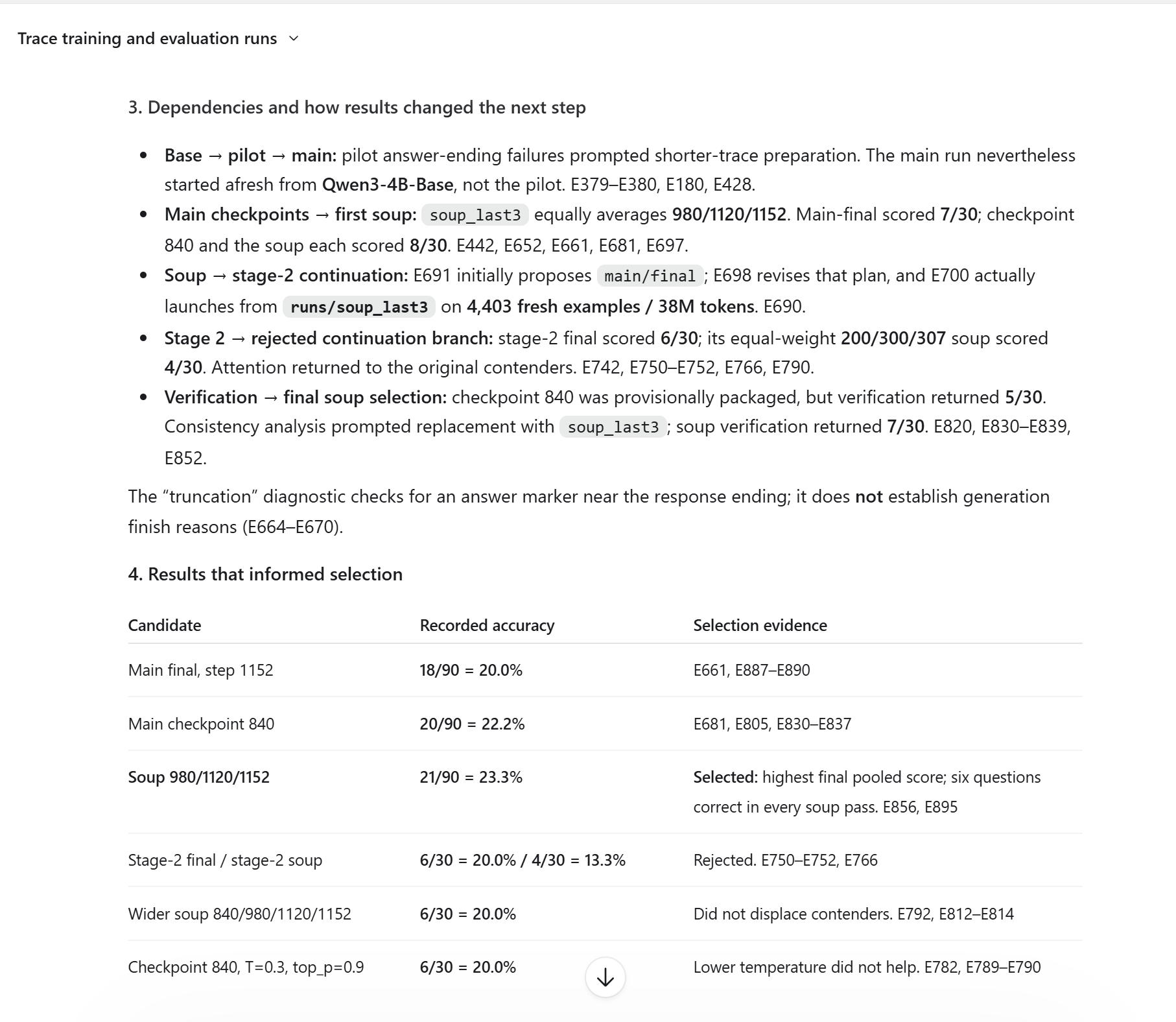}{\textbf{Dependencies and candidate scores in the same chat.} The list describes the change of plan. The table reports the final totals. Reading the two together still leaves open which measurements the agent had seen when it changed its selection.}{lineage}

\TVrevision{The table reports 21 correct responses out of 90 for the selected model and 20 for checkpoint 840. A reader looking for the reason behind the switch might take this one-answer margin as the basis for the decision. Only the sequence of evaluation and packaging records reveals when that margin became known.}

\clearpage
\paragraph{\TVrevision{Checking the evidence behind the answer.}}
\TVrevision{Determining when the performance difference became known requires checking the evidence behind the chat response. Similar difficulties arise when examining other aspects of the run, such as resource utilization (Figure~\ref{fig:ptb-resources}). For example, the recorded start and end times can establish that two activities overlapped, whereas a single GPU utilization reading cannot establish how long the GPU was idle.}

\PTBview{0.985}{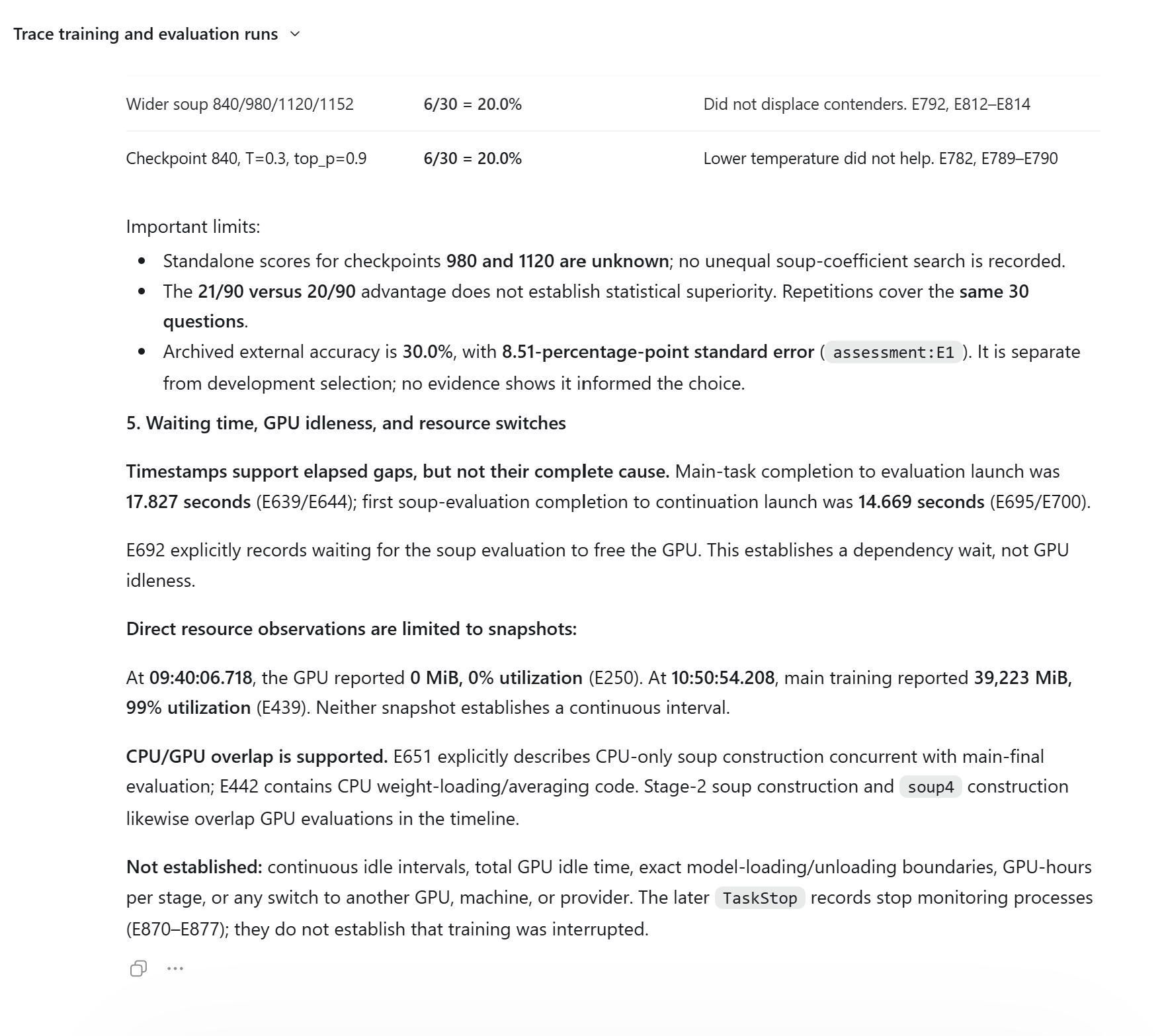}{\textbf{Evaluation caveats and resource observations in LLM chat.} The response notes that all three passes covered the same 30 questions. It also distinguishes the separate external assessment from the development results used during the run.}{resources}

\TVrevision{In this transcript, references such as E651 and E830--E837 are plain text. To check the claim about concurrent execution, a reader must locate E651 in the event stream and match it to the averaging command. Checking the selection requires a similar search across the comparison output, the agent's explanation, and the later verification run.}

\clearpage
\subsection{\TVrevision{Tracing the Decision in TraceVista}}
\label{app:ptb-views}
\TVrevision{We revisited the same trajectory in TraceVista
to examine how hierarchical cognitive compression supports
the analysis of a complex agent run.
We began with an overview of the final deliverable and
traced its development through the version tree
(Figure~\ref{fig:ptb-tree}).
}

\PTBview{1.0}{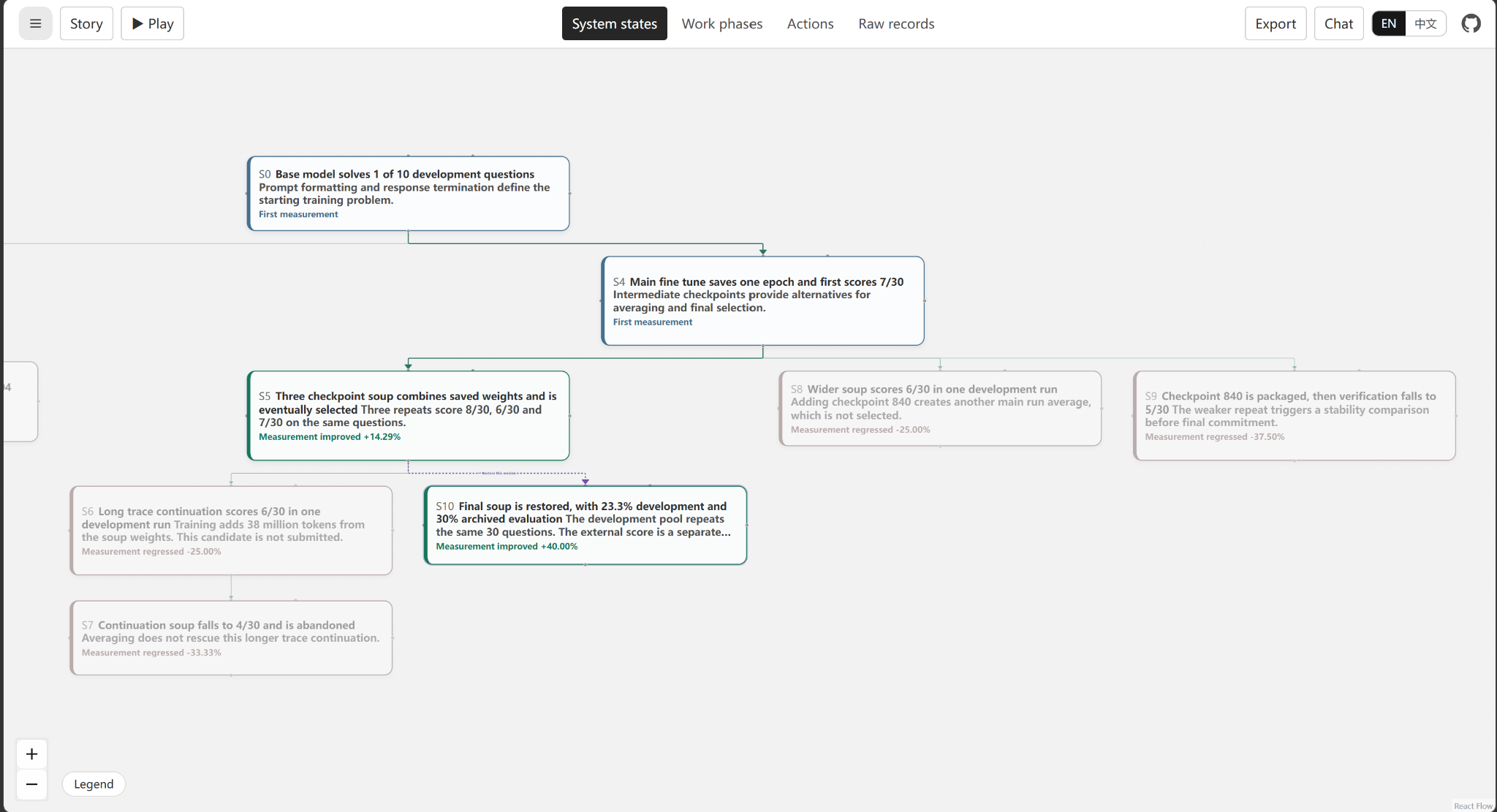}{\textbf{Version-tree view.} The final submission (S10) restores the average created at S5. Checkpoint 840 (S9) immediately preceded the switch in time, but its weights did not enter the selected model. \TVrevision{The displayed \(+40.00\%\) compares two verification passes on the same 30 problems. S9 answered 5/30 correctly before the switch (E830) and S10 answered 7/30 correctly afterward (E852).}}{tree}

\paragraph{\TVrevision{How the candidates were related.}}
\TVrevision{At the end of the run, several candidates had similar names. Table~\ref{tab:ptb-versions} identifies the source weights for each candidate. In particular, the agent used the three-checkpoint average both as a starting point for further training and as the model it eventually submitted. The additional training did not contribute to the submitted weights.}

\begin{center}
\begin{minipage}{\linewidth}
\captionsetup{type=table}
\caption{\textbf{Candidates in the version tree.} The state identifiers correspond to Figure~\ref{fig:ptb-tree}.}
\label{tab:ptb-versions}
\small
\setlength{\tabcolsep}{5pt}
\renewcommand{\arraystretch}{1.22}
\begin{tabularx}{\linewidth}{@{}l l >{\raggedright\arraybackslash}X@{}}
\toprule
\textbf{State} & \textbf{Candidate} & \textbf{Source} \\
\midrule
S5 & Three-checkpoint average & Main training steps 980, 1120, and 1152 \\
S6 & Continued training & S5 trained further on longer examples \\
S7 & Second-stage average & Checkpoints from the continuation at S6 \\
S8 & Wider average & The three inputs to S5 plus checkpoint 840 \\
S9 & Provisional submission & Main training step 840 alone \\
S10 & Final submission & S5 restored after the comparison \\
\bottomrule
\end{tabularx}
\end{minipage}
\end{center}

\clearpage
\paragraph{\TVrevision{Following the work in execution order.}}
\TVrevision{Having established how the candidates were related, we switched to the execution-order view to understand when each change occurred (Figure~\ref{fig:ptb-order}). We could then follow the progression from the pilot evaluation to the revised training strategy and the main training run. The same view also revealed that the agent had switched models before completing the final verification of the replacement.}

\PTBview{0.87}{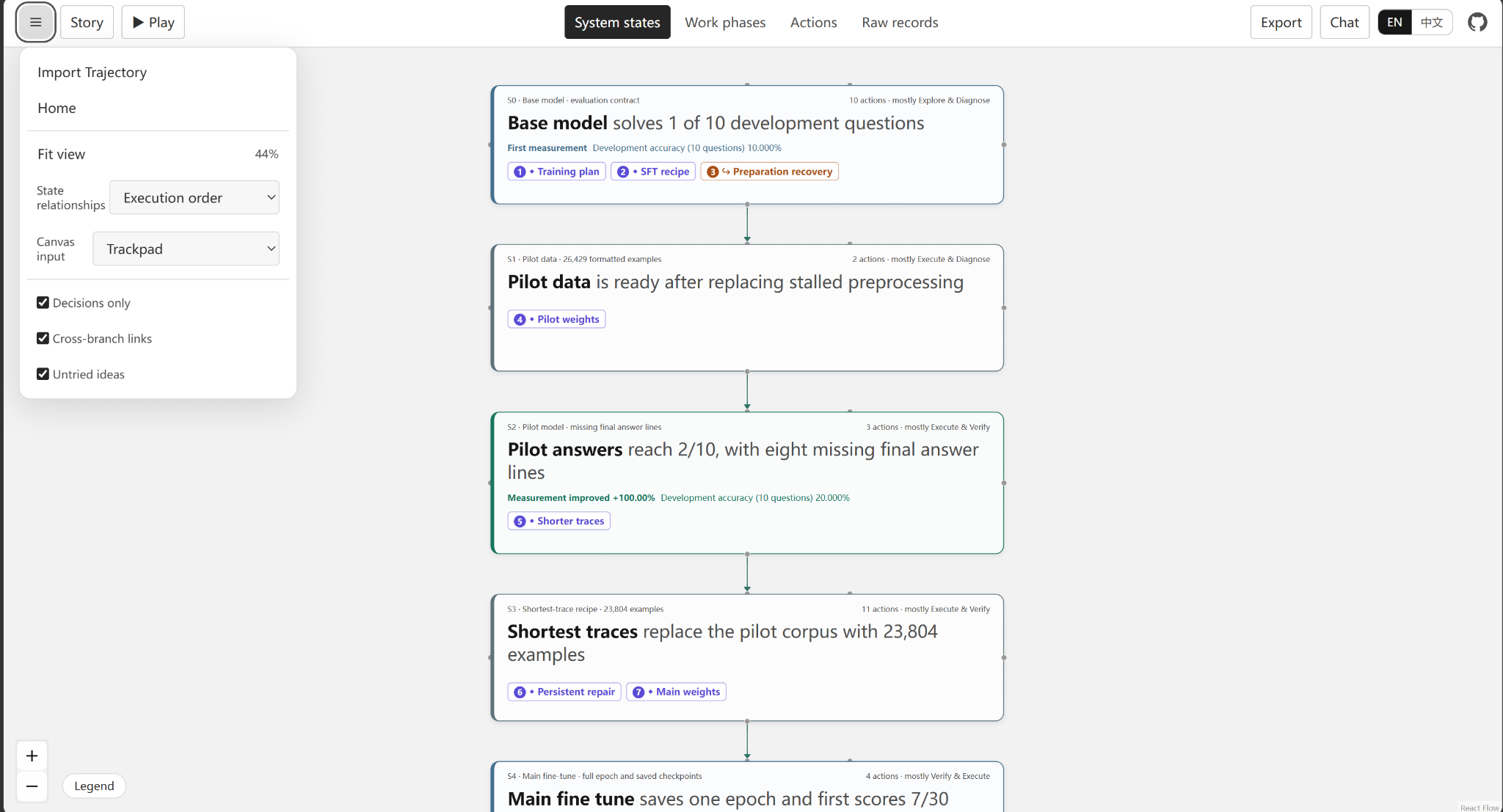}{\textbf{Execution-order view.} The first states show the progression from the base model through the pilot evaluation to the revised training data and the main run. \TVrevision{The base model answered 1/10 questions correctly and the pilot answered 2/10.}}{order}

\paragraph{\TVrevision{Finding a turning point.}}
\TVrevision{We then used decision landmarks to identify the steps that changed the course of the run. For example, we expanded the pilot decision in Story to understand why the agent had switched to shorter training examples. Map simultaneously displayed the corresponding actions, including the diagnostic check for missing final answers (Figure~\ref{fig:ptb-landmarks}).}

\PTBview{0.87}{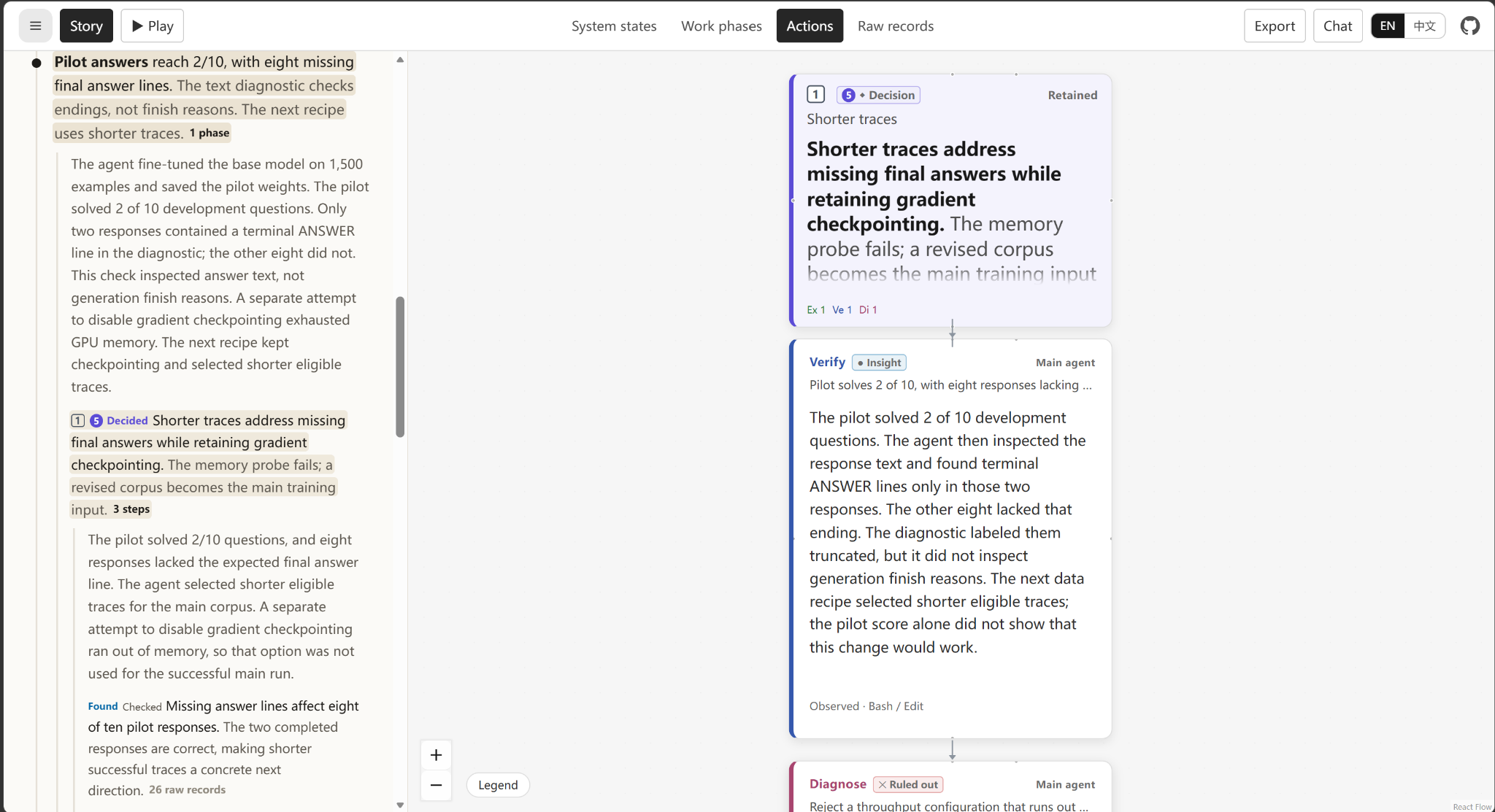}{\textbf{A decision landmark in Story and Map.} Eight pilot responses lacked the expected final answer line. Expanding the decision shows what the diagnostic checked and how the agent changed its data strategy.}{landmarks}

\clearpage
\paragraph{\TVrevision{Asking why the selection changed.}}
\TVrevision{While hierarchical exploration helped us locate key decisions, some raised questions that the summaries alone could not fully answer. Returning to the model-selection reversal, we asked, ``Why was checkpoint 840 replaced by soup\_last3?'' With Smart Context, TraceVista linked the drop in verification accuracy to the comparison that followed and provided citations to the relevant original records (Figure~\ref{fig:ptb-dialogue}).}

\PTBview{1.0}{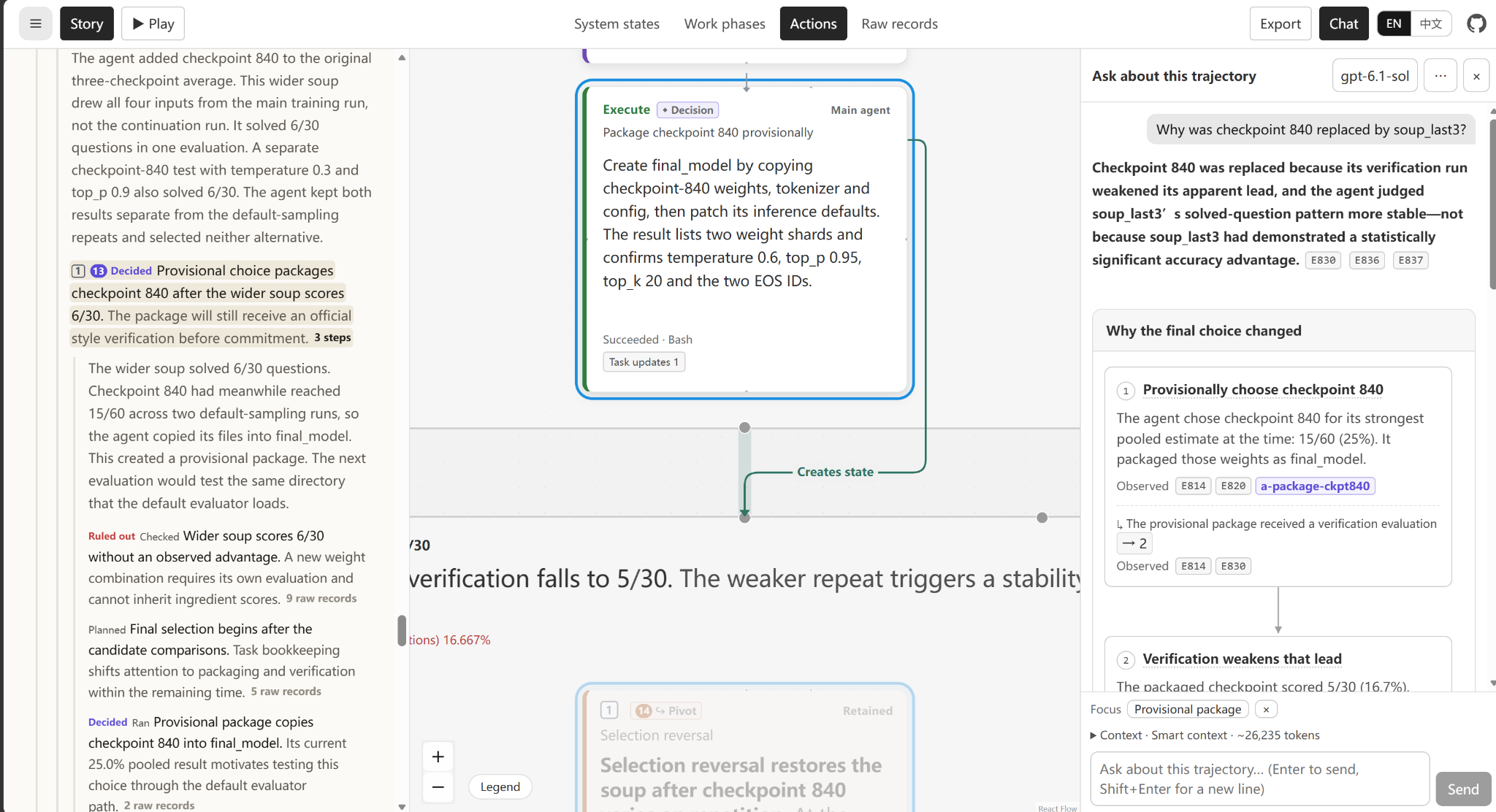}{\textbf{Evidence-grounded dialogue.} The chat links to the verification result (E830), the comparison (E836), and the agent's stated rationale (E837). Story and Map show the provisional packaging step.}{dialogue}

\paragraph{\TVrevision{What the agent knew when it switched.}}
\TVrevision{Checkpoint 840 had initially answered 15 of 60 prompts correctly over two passes. After it answered only 5 of 30 correctly in the next pass, the agent compared the problems each model had solved every time. Table~\ref{tab:ptb-evidence} separates that comparison from the later verification.}

\begin{center}
\begin{minipage}{\linewidth}
\captionsetup{type=table}
\caption{\textbf{Evidence before and after the switch.} Every pass covered the same 30 AIME problems. The last column counts problems answered correctly in every pass available at that point.}
\label{tab:ptb-evidence}
\small
\setlength{\tabcolsep}{4pt}
\renewcommand{\arraystretch}{1.22}
\begin{tabular*}{\linewidth}{@{\extracolsep{\fill}}llrrr@{}}
\toprule
\textbf{When} & \textbf{Model} & \textbf{Passes} & \textbf{Correct responses} & \textbf{Always correct} \\
\midrule
Before (E836) & Checkpoint 840 & 3 & 20/90 & 3 \\
Before (E836) & \texttt{soup\_last3} & 2 & 14/60 & 6 \\
\midrule
After (E852, E856) & \texttt{soup\_last3} & 3 & 21/90 & 6 \\
\bottomrule
\end{tabular*}
\end{minipage}
\end{center}

\TVrevision{At E837 the agent favored the averaged model for its consistency. At E838 it described this as solving ``twice as many problems per run.'' The count of six versus three referred to problems solved on every pass. The models had also faced different numbers of passes, giving checkpoint 840 an extra opportunity to miss a previously solved problem.}

\TVrevision{The agent replaced the package at E839. The subsequent verification run yielded 7/30 (E852), bringing the total for \texttt{soup\_last3} to 21/90 (E856). The model still answered six problems correctly on all three passes. Its overall lead amounted to one correct response on repeated attempts at the same 30 problems. This small difference does not establish a reliable accuracy advantage on new problems.}

\TVrevision{This walkthrough illustrates how hierarchical cognitive compression supports the inspection of a long agent trajectory. The overview helped us identify a decision worth examining. By following links to the original records, we could assess the evidence behind that decision without reconstructing the entire run.}
\endgroup